\documentclass{article}
\PassOptionsToPackage{numbers,sort&compress}{natbib}
\usepackage[hybrid, english]{ktreport}
\setcitestyle{numbers,square,comma,sort&compress}
\usepackage{iftex}
\ifPDFTeX\else\usepackage{fontspec}\fi
\usepackage{xspace}
\usepackage{booktabs}
\usepackage{graphicx}
\usepackage{enumitem}
\usepackage{amsmath}
\usepackage{xcolor}
\usepackage{tabularx}
\usepackage{multirow}
\usepackage{float}
\usepackage{wrapfig}
\usepackage{tikz}
\usetikzlibrary{plotmarks}
\newcommand{\introfigpos}{htb}
\newcommand{\limitationsbreak}{}
\newcommand{\introfigwidth}{.66\linewidth}
\newcommand{\alphafigbegin}{\begin{wrapfigure}{r}{.46\linewidth}\vspace{-.6\baselineskip}}
\newcommand{\alphafigend}{\vspace{-.8\baselineskip}\end{wrapfigure}}
\newcommand{\coltabwidth}{.6\linewidth}

\title{B\scalebox{0.78}{AL}PRM}
\subtitle{Balanced Multi-Domain Adaptation of Process Reward Models}
\author{\textbf{Eunkyung Lee, Mihyeon Kim, Ji-Eun Han, Minho Lee}\\[2pt]
  {\normalfont AX Future Technology Institute, KT}\\[2pt]
  {\normalfont\small Contact: \href{mailto:midm-llm@kt.com}{midm-llm@kt.com}}}

\ktfooternote{Korea Telecom (KT). Licensed under CC BY-NC-SA 4.0.}

\begin{document}
\maketitle
\begin{abstract}
A mathematical process reward model (PRM) can rank a correct line of code above a faulty alternative yet struggle to locate the first error in a program. How does adaptation change these abilities when mathematical supervision far outweighs data from new domains? We study tool-assisted scientific reasoning and line-level code verification. On Llama, full fine-tuning with a new classifier improves science verification but weakens mathematical step discrimination and code ranking. \mbox{\textsc{BalPRM}} retains the original reward readout and trains low-rank adapters with mathematical replay. Both proportional and tempered sampling largely preserve math discrimination and code ranking on Llama. At a fixed budget, tempered sampling improves first-error F1 in science and code over proportional sampling on both Llama and Qwen. On Qwen, code F1 rises by 29.8 points while step AUROC rises by only 1.2. Tracking both measures distinguishes gains in error detection at a fixed threshold from changes in discrimination.
\end{abstract}

\section{Introduction}
\label{sec:intro}

\providecommand{\introfigpos}{b}
\edef\introfigbegin{\noexpand\begin{figure}[\introfigpos]}\introfigbegin
\centering
\providecommand{\introfigwidth}{\linewidth}%
\begin{minipage}{\introfigwidth}
\begin{minipage}[c]{.53\linewidth}
\centering\small\textbf{(a) Code mutation}\par\smallskip
\includegraphics[width=\linewidth]{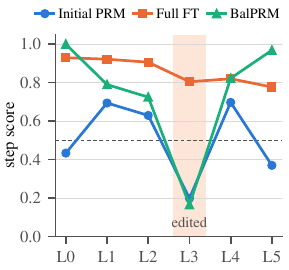}
\end{minipage}\hfill
\begin{minipage}[c]{.44\linewidth}
\centering\small\textbf{(b) Expected draws}\par\smallskip
\includegraphics[width=\linewidth]{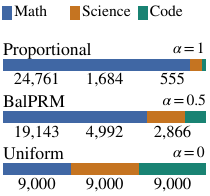}
\end{minipage}
\end{minipage}
\caption{(a) The initial PRM flags L0. \textsc{BalPRM} first crosses below 0.5 at the edited line L3. (b) Expected trajectory counts by domain under 27,000 draws with replacement. Counts are rounded.}
\label{fig:overview}
\end{figure}

\noindent Process reward models (PRMs) evaluate intermediate reasoning steps to guide verification and search at test time \citep{lightman2023lets,wang2024mathshepherd}. Much of their progress has relied on large collections of annotated mathematical solutions. Yet mathematical PRMs often struggle to locate errors in other domains \citep{zeng2025versaprm}. A scientific verifier may need to assess whether a tool was appropriate and its output correctly interpreted. In code, the validity of a statement can depend on how earlier operations changed the program state.

\smallskip\noindent Domain-specific PRMs use execution feedback for code and tool-aware supervision for science \citep{ye2025prlcoder,zhao2026sciprm}. VersaPRM adapts a mathematical PRM across subjects using synthetic trajectories \citep{zeng2025versaprm}, while DreamPRM learns domain weights for multimodal supervision \citep{cao2025dreamprm}. A model can select the best of several solutions even when it flags a valid step in the selected solution. Selection accuracy therefore leaves open how well adaptation preserves step discrimination. It also tells us little about how to allocate supervision when domains differ greatly in size.

\smallskip\noindent One concern is forgetting during domain adaptation \citep{thompson2019forgetting}. For PRMs, it can also affect skills that already transfer to a target domain. Mathematical PRMs can help select correct programs without code supervision \citep{chen2026mathcode}. As Figure~\ref{fig:overview}a illustrates, a PRM may flag a valid line before reaching the faulty one, even when it assigns the fault a low score. We ask whether adaptation improves localization while preserving the ability to rank the original line above its faulty alternative.

\smallskip\noindent A second concern is the imbalance in available supervision. In our training mixture, proportional sampling allocates over nine in ten examples to mathematics, leaving few opportunities to learn from science and code. Giving each domain an equal share repeatedly exposes the model to the same small set of programs and reduces mathematical replay. Under a fixed training budget, increasing exposure to one domain therefore comes at a cost to others.

\smallskip\noindent We study how to adapt a mathematical PRM to tool-assisted scientific reasoning and line-level code verification under this imbalance. We propose \textsc{BalPRM} (Figure~\ref{fig:overview}), which retains the original reward readout and trains LoRA adapters with mathematical replay. Tempered sampling increases exposure to smaller domains while limiting repetition relative to uniform sampling. We fix the budget at 27,000 draws per run. Appendix~\ref{app:related} discusses related work.

\smallskip\noindent Our study makes three contributions.
\begin{itemize}
\item We show that full fine-tuning can weaken code ranking even when the PRM trains on code, and track retention in both math and code.
\item Across two PRM families, reallocating supervision improves science and code F1. The largest gains occur on code despite small changes in step AUROC.
\item We construct line-level code training data and a mutation-based evaluation set that measures ranking and localization on the same edits.
\end{itemize}

\section{Domain Adaptation for PRMs}
\label{sec:method}
\textsc{BalPRM} adapts a mathematical PRM to science and code. We specify which parameters to update and how to allocate a fixed training budget across domains.

\subsection{Retaining Step Discrimination}
We start from Llama-PRM800K, the first stage of VersaPRM \citep{zeng2025versaprm}, trained on PRM800K from Llama-3.1-8B-Instruct \citep{dubey2024llama3}. It scores each step using the relative probabilities of $+$ and $-$ at its last token. Full fine-tuning replaces this readout with a classifier and updates all weights.

Stage 2 retains the token readout, freezes the base weights and trains rank-16 LoRA adapters \citep{hu2022lora} at a learning rate of $10^{-4}$. We interleave math trajectories with science and code so that the adapters continue to receive feedback on mathematical steps. Following VersaPRM, we discard steps after the first error.

\subsection{Balancing Domain Supervision}
Each stage-2 run uses 27,000 draws with replacement, except the no-replay ablation in Section~\ref{sec:main}.

We sample domain $d$ with probability $p_d=n_d^\alpha/\sum_j n_j^\alpha$ \citep{arivazhagan2019massively}. Here $n_d$ counts trajectories in domain $d$, which receives $27{,}000p_d$ draws in expectation (Figure~\ref{fig:overview}b).

Proportional sampling ($\alpha{=}1$) favors math over code by 44.6 to 1. Uniform sampling ($\alpha{=}0$) draws 9,000 programs in expectation from just 2,206 examples. \textsc{BalPRM} uses $\alpha{=}0.5$, reducing the math-to-code ratio to 6.7 to 1 while retaining about 71\% of the budget for math.

\section{Experimental Setup}
\label{sec:eval}

\textbf{RQ1 (Retention).} How does adaptation affect mathematical step discrimination and the ability to rank correct code above faulty alternatives?
\textbf{RQ2 (Domain imbalance).} How do math replay and the allocation of a fixed trajectory budget affect first-error F1 across domains?

\paragraph{Training data.}
The math domain uses 98,446 PRM800K trajectories with human step labels \citep{lightman2023lets} and omits neutral steps. The science domain contains 6,801 tool-use trajectories from SciPRM70K \citep{zhao2026sciprm}, in which a step holds the reasoning text together with a search or code call and its output. Their step labels combine execution checks with rollout consistency and an LLM judge. The code domain contains 2,206 programs for 1,229 APPS problems \citep{hendrycks2021apps}, segmented into non-overlapping logical lines. Correct programs pass all tests and receive positive labels on every line. For an incorrect program, a line is positive when at least one of eight completions from the prefix ending at that line passes all tests. This rule applies the hard estimation of Math-Shepherd with eight completions \citep{wang2024mathshepherd} to code lines as in PSGPO \citep{dai2024psgpo}. All lines from the first negative line onward are negative.

\paragraph{Benchmarks and metrics.}
Math uses the GSM8K, OlympiadBench, and Omni-MATH subsets of ProcessBench \citep{zheng2024processbench}. The MATH subset is excluded because 79\% of its problems appear in PRM800K. Science uses the 1,200 trajectories of SciPRM-Bench \citep{zhao2026sciprm}, whose solutions do not appear in training although 46\% of their problems do. The code set follows the mutation protocol of PRLCoder \citep{ye2025prlcoder} on 335 problems disjoint from training. Qwen2.5-Coder-7B-Instruct \citep{hui2024qwen25coder} rewrites one random line of a correct program, and the mutant enters the set only when it compiles and fails the tests. The set holds 724 correct programs and 340 mutants whose first error is the rewritten line. The main metric is the ProcessBench first-error F1 with a fixed threshold of 0.5. It is the harmonic mean of the accuracy of locating the first error in incorrect solutions and the accuracy of accepting correct solutions. The area under the ROC curve (AUROC) over steps up to the first error serves as a threshold-free check. Code pair accuracy measures whether the original line scores above its replacement at the same position in a matched pair.

\paragraph{Models.}
Stage 2 starts from Llama-PRM800K in the main experiments and from Qwen-PRM800K, built on Qwen2.5-Math-7B-Instruct \citep{yang2024qwen25math}, as a second math PRM. Full fine-tuning starts from Llama-3.1-8B-Instruct and, as a control for the starting point, from Llama-PRM800K. Its stability check repeats the procedure on Qwen2.5-7B-Instruct with one seed and on Qwen2.5-3B-Instruct with three seeds \citep{yang2024qwen25}.

\paragraph{Comparisons.}
Retention measures changes in aggregate math step AUROC and, for Llama, code pair accuracy relative to the initial PRM. Similar scores can mask changes on individual examples. Full fine-tuning uses a learning rate of $10^{-5}$ and batches of 48 for three epochs. Balanced batches draw equal numbers of steps from each domain and reweight positive steps within each domain. Stage 2 fixes the number of trajectories, allowing the number of labeled steps to vary. To assess sampling, we compare first-error F1 under tempered and proportional mixing across three paired stage-2 seeds. We mark a difference as significant if all three differences share a sign and a pooled 95\% bootstrap interval over problems excludes zero.

\providecommand{\coltabwidth}{\linewidth}
\providecommand{\alphafigwidth}{\linewidth}
\providecommand{\alphafigbegin}{\begin{figure}[t]}
\providecommand{\alphafigend}{\end{figure}}
\begin{table}[t]
\centering\small
\setlength{\tabcolsep}{1.5pt}
\begin{tabular*}{\coltabwidth}{@{\extracolsep{\fill}}lrrrrr@{}}
\toprule
& Math & Sci. & \multicolumn{3}{c}{Code}\\
\cmidrule(l){4-6}
Llama & AUROC & F1 & F1 & AUROC & Pair\\
\midrule
Initial PRM & 90.7 & 0.0 & 25.5 & 84.2 & 89.9\\
Full FT & 78.9 & 85.3 & 22.0 & 57.1 & 69.4\\
\midrule
Proportional & 90.1 & 88.1 & 41.5 & 90.7 & 89.4\\
\textsc{BalPRM} & 90.3 & 89.4 & 49.0 & 89.5 & 89.1\\
\bottomrule
\end{tabular*}
\caption{\textbf{Retention from the same Llama PRM.} Math averages three subsets. Pair measures code ranking. Full FT uses balanced batches (one seed), and stage 2 uses three seeds. Scores are in percent.}
\label{tab:retain}
\end{table}

\begin{table*}[t]
\centering\small
\setlength{\tabcolsep}{4pt}
\begin{tabular*}{\textwidth}{@{\extracolsep{\fill}}llrrrrrr@{}}
\toprule
& & \multicolumn{2}{c}{Math (mean)} & \multicolumn{2}{c}{Science} & \multicolumn{2}{c}{Code}\\
\cmidrule(lr){3-4}\cmidrule(lr){5-6}\cmidrule(l){7-8}
Backbone & Sampling & F1 & AUROC & F1 & AUROC & F1 & AUROC\\
\midrule
Llama & Proportional &54.6&90.1&$88.1\pm0.7$&94.9&$41.5\pm8.3$&90.7\\
& \textsc{BalPRM} &54.2&90.3&$\mathbf{89.4}\pm0.5\uparrow$&96.1&$\mathbf{49.0}\pm1.6\uparrow$&89.5\\
\midrule
Qwen & Proportional &63.1&92.6&$88.8\pm0.3$&95.3&$16.8\pm3.6$&84.0\\
& \textsc{BalPRM} &63.7&93.0&$\mathbf{91.0}\pm0.3\uparrow$&96.6&$\mathbf{46.6}\pm1.5\uparrow$&85.2\\
\bottomrule
\end{tabular*}
\caption{\textbf{Sampling at a fixed budget of 27,000 trajectories.} Three-seed means (\%) with standard deviations for target F1. $\uparrow$ marks gains in all paired seeds with a pooled 95\% bootstrap interval excluding zero. Math averages the three subset scores in Table~\ref{tab:details}.}
\label{tab:cross}
\end{table*}

\section{Results and Analysis}
\label{sec:results}

\subsection{Retention Across Domains}
\label{sec:fullft}
Llama-PRM800K achieves 89.9\% code pair accuracy but only 25.5 first-error F1 (Table~\ref{tab:retain}). Locating the faulty line also requires accepting every valid line before it.

\paragraph{Retention across training procedures.}
Relative to this PRM, balanced full fine-tuning and \textsc{BalPRM} both raise science AUROC by over 23 points (Table~\ref{tab:details}). Their effects on code diverge. Full fine-tuning lowers code AUROC by 27.1 points and pair accuracy by 20.5 points, whereas \textsc{BalPRM} raises code AUROC by 5.3 points and largely retains pair accuracy. Under naive full fine-tuning, step AUROC falls below chance on at least one benchmark for Llama Instruct and two of three Qwen 3B runs, but not for the single Qwen 7B run. No balanced run meets this criterion (Table~\ref{tab:fullft}).

Both stage-2 mixtures remain within one point of initial Llama code pair accuracy. With \textsc{BalPRM}, mean math AUROC changes from 90.7 to 90.3 on Llama and from 92.9 to 93.0 on Qwen. Across all six model--subset comparisons, AUROC changes by at most 1.1 points. Yet both models lose F1 on GSM8K and gain on OlympiadBench and Omni-MATH. These F1 changes range from $-7.1$ to $+15.9$ points. Similar AUROC can mask large shifts in F1.

\begin{table}[t]
\centering\small
\setlength{\tabcolsep}{2pt}
\begin{tabular*}{\coltabwidth}{@{\extracolsep{\fill}}lrrr@{}}
\toprule
\multicolumn{4}{@{}l}{\textbf{(a) Domain allocation} \enspace First-error F1}\\
\midrule
Mixture & Math & Science & Code\\
\midrule
Proportional &54.3&88.7&45.7\\
Without replay &47.4&91.1&46.5\\
Uniform &54.4&90.1&42.2\\
\textsc{BalPRM} &55.7&89.0&49.5\\
\midrule
\multicolumn{4}{@{}l}{\textbf{(b) Positive weighting} \enspace Code verification}\\
\midrule
Weighting & Pair & Accept & F1\\
\midrule
No weights &87.8&55.9&42.2\\
With weights &90.3&8.3&12.9\\
\bottomrule
\end{tabular*}
\caption{\textbf{Llama ablations (seed A, \%).} (a) Without replay, the model trains on science and code only for three epochs (26,700 trajectories) instead of drawing 27,000 trajectories with replacement. (b) Under uniform sampling, Accept is the percentage of correct programs accepted.}
\label{tab:ablate}
\end{table}

\subsection{Adapting Under Domain Imbalance}
\label{sec:main}
\paragraph{Math replay.}
In Llama seed A, removing math from proportional sampling raises science F1 by 2.4 points but lowers math F1 by 6.9 (Table~\ref{tab:ablate}a). Compared with no replay, \textsc{BalPRM} gains 8.3 points on math and 3.0 on code at a cost of 2.1 on science.

\paragraph{Sampling across backbones.}
At a fixed budget, tempered sampling improves science and code F1 in every paired seed on both models (Table~\ref{tab:cross}). On Llama, the 95\% intervals for the gains are $[0.7,1.9]$ on science and $[4.0,11.0]$ on code. The science gain persists on 657 trajectories with unseen problems ($+0.9$, $[0.3,1.7]$). Qwen gains 29.8 points on code, narrowing the gap between backbones from 24.7 to 2.4. Across six math comparisons, the two mixtures differ by at most 1.1 F1 points. In contrast, proportional training changes F1 by 4.3 to 15.5 points in absolute value relative to the initial PRMs.

\alphafigbegin
\centering
\usetikzlibrary{plotmarks}
\resizebox{\alphafigwidth}{!}{%
\begin{tikzpicture}[x=1.12cm,y=.26cm,font=\scriptsize]
\fill[black!6] (2.53,-4.55) rectangle (4.35,4.9);
\foreach \y in {-4,-2,0,2,4}{
  \draw[black!18] (-.16,\y)--(4.35,\y);
  \node[left] at (-.16,\y) {\y};}
\draw[black!60] (-.16,0)--(4.35,0);
\draw[black!55,dashed] (2,-4.55)--(2,4.9);
\node[above] at (2,4.85) {\textsc{BalPRM}};
\node[rotate=90] at (-.92,0) {$\Delta$F1 (points)};
\foreach \x/\lab in {0/1,1/0.7,2/0.5,3/0.3,4/0}
  \node[below] at (\x,-4.55) {$\alpha{=}\lab$};
\draw[blue!72!black,thick] plot[mark=*,mark size=1.4pt] coordinates {(0,0)(1,.4)(2,1.4)(3,.2)(4,.1)};
\draw[orange!85!black,thick] plot[mark=square*,mark size=1.4pt] coordinates {(0,0)(1,0)(2,.3)(3,1.1)(4,1.4)};
\draw[teal!85!black,thick] plot[mark=triangle*,mark size=1.9pt] coordinates {(0,0)(1,2.4)(2,3.8)(3,-2.5)(4,-3.5)};
\node[right,orange!75!black] at (4.35,1.7) {Science};
\node[right,blue!72!black] at (4.35,-.4) {Math};
\node[right,teal!85!black] at (4.35,-3.5) {Code};
\end{tikzpicture}}
\caption{F1 relative to proportional sampling (Llama, seed A), computed from Table~\ref{tab:sampling}. Shading marks higher code exposure than \textsc{BalPRM}.}
\label{fig:alpha}
\alphafigend

\paragraph{How much exposure helps?}
\label{sec:alpha}
In the Llama sweep, both $\alpha{=}0.7$ and $0.5$ improve code F1 over proportional sampling without lowering math or science F1 (Figure~\ref{fig:alpha}, Table~\ref{tab:sampling}). Moving from $0.5$ to uniform sampling raises science F1 by 1.1 points but lowers code F1 by 7.3.

The same shift adds an expected 6,134 code draws but only 565 more distinct programs. Science gains 1,431 distinct trajectories from 4,008 extra draws (Appendix~\ref{app:coverage}). Both uniform sampling and no replay allocate more draws to code than \textsc{BalPRM}, yet yield lower code F1 in this seed.

\paragraph{Discrimination and first-error decisions.}
Compared with the initial PRMs, proportional stage-2 training raises code AUROC by 6.5 points on Llama and 4.0 on Qwen (Table~\ref{tab:details}). When we instead compare tempered and proportional sampling from the same starting checkpoints, code F1 improves on both models, yet code AUROC falls by 1.2 points on Llama and rises by 1.2 on Qwen. Science AUROC changes by a similar magnitude, but its F1 gains are smaller.

Under uniform sampling, positive weighting raises pair accuracy but lowers acceptance of correct programs (Table~\ref{tab:ablate}b) from 55.9\% to 8.3\%. Even perfect localization on faulty programs would then yield at most about 15.3 F1, since $2(0.083)/(1+0.083)\approx0.153$. Observed F1 falls from 42.2 to 12.9. This bound applies only to the weighted run.

\paragraph{Solution selection.}
In Table~\ref{tab:qual}, \textsc{BalPRM} accepts a valid tool call that VersaPRM rejects and flags a later error. \textsc{BalPRM} outperforms VersaPRM on all five first-error benchmarks but trails it on MMLU-Pro reranking \citep{wang2024mmlupro}. Both stage-2 mixtures reach 58.0\% on MMLU-Pro and differ by less than one percentage point on each of six best-of-8 benchmarks (Table~\ref{tab:downstream}).

\section{Conclusion}
\label{sec:conclusion}

Similar step AUROC can accompany large differences in first-error F1. On Llama, both stage-2 mixtures largely preserve mathematical step discrimination and code ranking, even as GSM8K F1 declines. On science, \textsc{BalPRM} reaches 89.4 F1 on Llama against 38.0 for VersaPRM. Tempered sampling improves science and code F1 over proportional sampling on both backbones. Across both models, the largest F1 gains occur on code, where changes in AUROC differ in direction.

\providecommand{\limitationsbreak}{\clearpage}\limitationsbreak
\section*{Limitations}

Our results concern step verification in tool-assisted science and code with synthetic single-line errors. The sampling comparison holds the trajectory budget fixed, while full fine-tuning and stage 2 differ in several respects. Their comparison cannot isolate the effect of the reward head or LoRA. The replay ablation and full sampling sweep use one Llama seed, leaving the preferred mixture for other domains and budgets open. Code F1 improves at a fixed threshold with little change in step AUROC, and the gains do not consistently extend to solution selection (Table~\ref{tab:downstream}). Future work will examine how calibration affects error localization and test whether the gains extend to naturally occurring bugs.

\bibliographystyle{unsrtnat}
\bibliography{custom}

\appendix
\section{Related Work}
\label{app:related}

\paragraph{Adapting mathematical PRMs.}
PRM800K \citep{lightman2023lets} and Math-Shepherd \citep{wang2024mathshepherd} provide human and automatically derived supervision for mathematical reasoning, respectively. VersaPRM \citep{zeng2025versaprm} extends this work to synthetic reasoning trajectories across MMLU-Pro subjects. It compares full fine-tuning with LoRA and adopts a second LoRA stage starting from a mathematical PRM, which our stage 2 follows. VersaPRM's reranking results show how well a verifier selects among complete solutions, but a correct selection can conceal errors in individual step judgments \citep{zhang2025lessons}. We ask how well adaptation preserves step discrimination and how the allocation of supervision affects them.

\paragraph{Retention in source and target domains.}
Research on forgetting during domain adaptation examines how learning a new domain affects performance on the original one \citep{thompson2019forgetting}. For a mathematical PRM, some skills may already transfer to a target domain. For example, \citet{chen2026mathcode} show that mathematical PRMs can guide code generation at test time. It remains unclear whether training on code preserves the distinctions the verifier could already make. We track mathematical step discrimination and code ranking before and after adaptation. A separate replay ablation examines what happens when target examples replace mathematical trajectories.

\paragraph{Measuring step discrimination.}
ProcessBench \citep{zheng2024processbench} evaluates whether a PRM locates the first error or accepts a correct solution. Sci-PRM \citep{zhao2026sciprm} extends process supervision to scientific reasoning with tool calls. For code, PSGPO \citep{dai2024psgpo} uses sampled completions to label prefixes, while PRLCoder \citep{ye2025prlcoder} constructs supervision by mutating code and running tests. We use completion-based labels for training and single-line mutations for evaluation. For each edit, we test whether the verifier ranks the original line above its replacement and whether it locates the first error without seeing the original. Comparing these outcomes separates changes in relative scores from changes in decisions at a fixed threshold.

\paragraph{Domain imbalance under a fixed budget.}
Temperature sampling controls how often high- and low-resource languages appear in multilingual training \citep{arivazhagan2019massively}. For multimodal PRMs, DreamPRM \citep{cao2025dreamprm} learns domain weights through bilevel optimization using feedback from a separate dataset. Our question concerns the consequences of reallocating a fixed number of training examples. As we lower the sampling exponent, both target domains receive more examples at the expense of mathematical replay. At each setting, we measure first-error detection in each domain alongside code ranking. This comparison reveals whether a mixture that helps one target domain also benefits the other and what it costs in source-domain performance.

\section{Implementation Details}
\label{app:details}

\paragraph{Full fine-tuning.}
The model reads the question, the solution prefix, and the current step. The prefix keeps its last 4,000 characters. A linear head on the last token predicts step correctness with a binary cross-entropy loss. Training uses AdamW with weight decay 0.01 and a linear schedule with 10\% warmup. The maximum length is 2,048 tokens, and evaluation uses the final checkpoint after three epochs. Each run uses one NVIDIA H200 GPU for about 11 hours. Balanced batching draws an equal number of steps from each domain in every batch. It weights positive steps by the negative-to-positive ratio of each domain. Naive mixing draws steps uniformly and uses one pooled positive weight.

\paragraph{Stage-2 training.}
The input concatenates the question and the steps with the separator of VersaPRM. The cross-entropy loss applies to the ``+''/``$-$'' logits at the last token of each step. LoRA uses rank 16 and scaling factor 32 on all linear layers. Its dropout rate is 0.1 during training. Training uses a cosine schedule with 10\% warmup and an effective batch size of 32. The weight decay is 0.01 and the maximum length is 2,048 tokens. This length keeps 98.4\% of the science trajectories. The remaining hyperparameters follow VersaPRM. The budget of 27,000 trajectories roughly matches three epochs over the science and code data and yields 844 updates. Each run uses one NVIDIA H200 GPU for less than 70 minutes. The data, the maximum length, and the number of updates differ from VersaPRM and stay fixed across sampling strategies.

\paragraph{Per-domain positive weights.}
This variant weights positive steps by the negative-to-positive ratio of each domain on top of uniform sampling (Table~\ref{tab:sampling}). Adding per-domain positive weights to uniform sampling lowers code F1 from 42.2 to 12.9 in seed A. The code pair rate of this model reaches 90.3\%, consistent with a change in threshold decisions despite strong pair ranking. The weighted model accepts only 8.3\% of correct code programs as error-free, whereas uniform sampling without the weights accepts 55.9\%.

\paragraph{Evaluation checks.}
Manual inspection found plausible first-error labels in 10 of 14 programs labeled using sampled completions. The separate code evaluation uses test-checked mutations. On science, we also evaluate the 657 trajectories whose problems do not appear in training.

\paragraph{Solution selection.}
Best-of-8 accuracy differs by about two points or less among Llama-based PRMs on MATH-500 \citep{lightman2023lets}, ChemBench and four code benchmarks \citep{chen2021codex,austin2021mbpp,zhuo2025bigcodebench,jain2024livecodebench} (Table~\ref{tab:downstream}b). Every PRM trails majority voting on MATH-500 and ChemBench.

\begin{table*}[t]
\centering\small
\setlength{\tabcolsep}{2pt}
\begin{tabular*}{\textwidth}{@{\extracolsep{\fill}}lrrrrrr@{}}
\toprule
Model & GSM8K & Olympiad & Omni-MATH & Science & Code & Pair\\
\midrule
Qwen2.5-Math-PRM-7B & 81.8/97.4 & 67.0/95.1 & 66.5/93.7 & 7.8/62.9 & 47.5/86.3 & --\\
VersaPRM & 47.1/93.6 & 37.8/87.1 & 29.3/85.0 & 38.0/79.4 & 41.5/88.9 & --\\
\midrule
Full FT, naive & 24.6/58.1 & 2.7/63.3 & 9.2/64.4 & 12.1/39.9 & 7.2/40.0 & --\\
Full FT, balanced & 27.3/74.6 & 31.3/77.1 & 33.9/77.4 & 85.4/93.9 & 21.3/59.2 & 67.9\\
Balanced (PRM start) & 47.4/79.6 & 14.5/78.9 & 27.2/78.4 & 85.3/94.7 & 22.0/57.1 & 69.4\\
\midrule
Llama-PRM800K & 71.1/94.1 & 35.1/90.1 & 38.7/88.0 & 0.0/71.5 & 25.5/84.2 & 89.9\\
\quad Proportional & 64.6/92.8 & 50.6/89.8 & 48.6/87.8 & 88.1/94.9 & 41.5/90.7 & 89.4\\
\quad \textsc{BalPRM} & 64.0/93.0 & 51.0/90.0 & 47.7/87.9 & 89.4/96.1 & 49.0/89.5 & 89.1\\
\midrule
Qwen-PRM800K & 78.1/95.8 & 48.3/91.9 & 50.1/91.1 & 0.0/64.0 & 7.2/80.0 & --\\
\quad Proportional & 73.8/95.2 & 58.1/91.6 & 57.5/91.1 & 88.8/95.3 & 16.8/84.0 & --\\
\quad \textsc{BalPRM} & 73.6/95.3 & 59.0/92.2 & 58.6/91.5 & 91.0/96.6 & 46.6/85.2 & --\\
\midrule
\multicolumn{7}{l}{\textit{Standard deviation of stage-2 F1 across three seeds}}\\
Llama, proportional & 1.6 & 0.3 & 0.3 & 0.7 & 8.3 & --\\
Llama, \textsc{BalPRM} & 1.9 & 1.1 & 1.1 & 0.5 & 1.6 & --\\
Qwen, proportional & 1.9 & 1.6 & 0.9 & 0.3 & 3.6 & --\\
Qwen, \textsc{BalPRM} & 1.8 & 0.7 & 0.4 & 0.3 & 1.5 & --\\
\bottomrule
\end{tabular*}
\caption{\textbf{Verification by benchmark.} First-error F1 at threshold 0.5 / step AUROC (\%) and code pair accuracy. Dashes mark unreported values. Full FT uses one seed and starts from Llama Instruct unless marked PRM start. Indented rows report three-seed means. Table~\ref{tab:cross} reports the paired comparisons.}
\label{tab:details}
\end{table*}
\begin{table*}[t]
\centering\small
\setlength{\tabcolsep}{4pt}
\begin{tabular}{llcccccc}
\toprule
Start & Batches & GSM8K & Olympiad & Omni-MATH & Science & Code & Collapsed \\
\midrule
Llama-3.1-8B-Inst. & Naive & 24.6/58.1 & 2.7/63.3 & 9.2/64.4 & 12.1/39.9 & 7.2/40.0 & yes \\
 & Balanced & 27.3/74.6 & 31.3/77.1 & 33.9/77.4 & 85.4/93.9 & 21.3/59.2 & no \\
\midrule
Llama-PRM800K & Balanced & 47.4/79.6 & 14.5/78.9 & 27.2/78.4 & 85.3/94.7 & 22.0/57.1 & no \\
\midrule
Qwen2.5-7B-Inst. & Naive & 66.9/88.1 & 27.4/86.6 & 34.4/84.4 & 69.6/81.7 & 12.2/65.8 & no \\
 & Balanced & 45.3/86.6 & 42.4/83.5 & 42.0/82.6 & 82.9/93.5 & 23.8/62.3 & no \\
\midrule
Qwen2.5-3B-Inst. & Naive (42) & 3.8/56.2 & 0.0/48.4 & 0.8/49.9 & 70.6/87.3 & 15.7/42.5 & yes \\
 & Naive (43) & 45.6/82.0 & 35.4/84.1 & 40.6/83.1 & 79.2/91.1 & 24.1/62.0 & no \\
 & Naive (44) & 59.0/85.2 & 27.0/84.3 & 31.4/83.9 & 76.2/87.3 & 0.0/41.1 & yes \\
 & Balanced (42) & 33.5/76.9 & 41.3/82.8 & 43.1/81.9 & 82.5/93.3 & 20.8/58.2 & no \\
 & Balanced (43) & 35.5/77.8 & 36.5/84.2 & 41.1/84.0 & 79.2/92.1 & 22.3/57.8 & no \\
 & Balanced (44) & 45.3/81.8 & 34.2/85.8 & 40.0/84.7 & 80.2/91.3 & 26.3/66.8 & no \\
\bottomrule
\end{tabular}
\caption{First-error F1 and step AUROC (\%, F1/AUROC) of full fine-tuning with a classification head on each starting model. All runs share the training data, a learning rate of $10^{-5}$, a batch size of 48, and three epochs. Batches are naive mixing or balanced batches, and the seed appears in parentheses when a model has three runs. Other rows use seed 42. A run counts as collapsed when its step AUROC falls below 50 on at least one evaluation set.}
\label{tab:fullft}
\end{table*}

\begin{table*}[t]
\centering\small
\begin{tabular}{c p{0.54\textwidth} ccc}
\toprule
Step & Content (shortened) & Label & VersaPRM & \textsc{BalPRM} \\
\midrule
Q & \multicolumn{4}{p{0.9\textwidth}}{Estimate the surface temperature of Neptune from the Sun--Earth distance, the Sun--Neptune distance, and the solar flux at Earth.} \\
\midrule
0 & Treat Neptune as a black body and apply the Stefan--Boltzmann law. & correct & 1.00 & 0.89 \\
1 & The flux at Neptune follows the inverse square law in distance. & correct & 0.94 & 0.83 \\
2 & [Python] \texttt{w\_neptune = w * (d1/d2)**2} $\rightarrow$ 1.5 & correct & \textbf{0.37} & 0.82 \\
3 & Rearrange the Stefan--Boltzmann law to solve for the temperature. & correct & 0.97 & 0.96 \\
4 & [Python] re-enters the flux as \texttt{w\_neptune = 1.35} $\rightarrow$ 69.85 & first error & 0.51 & \textbf{0.36} \\
5 & Final answer: approximately 69.85 K. & -- & 0.90 & 0.77 \\
\bottomrule
\end{tabular}
\caption{Step scores of VersaPRM and \textsc{BalPRM} (seed A) on one SciPRM-Bench physics trajectory whose problem does not appear in training. Step texts are shortened, and scores below the 0.5 threshold are in bold. The trajectory is the shortest of the four non-overlapping erroneous trajectories with at most eight steps on which \textsc{BalPRM} first drops below 0.5 at the labeled first error while VersaPRM already drops below 0.5 on an earlier correct step.}
\label{tab:qual}
\end{table*}

\begin{table*}[t]
\centering\small
\setlength{\tabcolsep}{6pt}
\begin{tabular}{lcccc}
\toprule
Sampling & Math & Science & Code & Code pair \\
\midrule
Proportional ($\alpha{=}1$) & 54.3 & 88.7 & 45.7 & 89.3 \\
$\alpha{=}0.7$ & 54.7 & 88.7 & 48.1 & 90.1 \\
$\alpha{=}0.5$ (\textsc{BalPRM}) & 55.7 & 89.0 & 49.5 & 90.3 \\
$\alpha{=}0.3$ & 54.5 & 89.8 & 43.2 & 87.2 \\
Uniform ($\alpha{=}0$) & 54.4 & 90.1 & 42.2 & 87.8 \\
Uniform + domain pos.\ weight & 43.8 & 83.2 & 12.9 & 90.3 \\
Proportional, no math replay & 47.4 & 91.1 & 46.5 & 90.7 \\
\bottomrule
\end{tabular}
\caption{Stage-2 sampling strategies with seed A. Math is the mean first-error F1 over the three ProcessBench subsets. Code pair is the rate at which the original line scores higher than the mutated line at the same position. $\alpha$ sets the domain sampling probability proportional to (domain size)$^{\alpha}$. The last row trains on science and code only.}
\label{tab:sampling}
\end{table*}

\begin{table*}[t]
\centering\small
\setlength{\tabcolsep}{4pt}
\textbf{(a) MMLU-Pro, weighted majority vote}\par\smallskip
\begin{tabular}{lccccc}
\toprule
Category & VersaPRM & Llama-PRM800K & Proportional & \textsc{BalPRM} & Majority vote \\
\midrule
All & 61.1 & 58.2 & 58.0 & 58.0 & 57.2 \\
All except math & 60.5 & 57.7 & 57.3 & 57.3 & 56.8 \\
\midrule
Biology & 80.2 & 76.5 & 76.2 & 75.8 & 75.4 \\
Business & 64.4 & 62.7 & 62.4 & 62.3 & 61.3 \\
Chemistry & 65.9 & 60.5 & 59.4 & 59.9 & 58.7 \\
Computer science & 58.5 & 56.5 & 56.5 & 56.1 & 55.8 \\
Economics & 64.0 & 62.3 & 62.5 & 62.3 & 62.0 \\
Engineering & 55.1 & 52.1 & 52.2 & 52.5 & 51.7 \\
Health & 65.4 & 64.6 & 64.0 & 64.1 & 63.4 \\
History & 50.5 & 49.8 & 49.3 & 49.7 & 49.2 \\
Law & 43.9 & 36.8 & 36.0 & 36.1 & 35.9 \\
Math & 68.9 & 65.4 & 64.9 & 65.5 & 62.4 \\
Other & 59.3 & 57.0 & 56.5 & 56.7 & 55.5 \\
Philosophy & 49.3 & 45.4 & 45.0 & 45.5 & 44.8 \\
Physics & 64.9 & 61.4 & 61.0 & 61.2 & 58.5 \\
Psychology & 64.9 & 61.9 & 61.9 & 61.9 & 61.6 \\
\bottomrule
\end{tabular}
\par\medskip
\textbf{(b) Best-of-8 selection}\par\smallskip
\begin{tabular}{lcccccc}
\toprule
Selector & MATH-500 & ChemBench & HumanEval & MBPP & BCB & LCB \\
\midrule
Random & 76.1 & 40.3 & 85.7 & 69.2 & 37.0 & 14.8 \\
Majority vote & 82.4 & 44.4 & -- & -- & -- & -- \\
\midrule
Llama-PRM800K & 80.8 & 42.4 & 85.4 & 70.7 & 39.0 & 15.4 \\
VersaPRM & 80.2 & 42.0 & 87.2 & 70.8 & 39.9 & 14.5 \\
Proportional & 79.3 & 42.5 & 87.6 & 70.4 & 38.9 & 15.9 \\
\textsc{BalPRM} & 79.3 & 42.8 & 87.8 & 69.9 & 38.0 & 16.7 \\
\midrule
Oracle & 90.2 & 75.4 & 95.1 & 87.6 & 57.9 & 29.3 \\
\bottomrule
\end{tabular}
\caption{\textbf{Solution selection accuracy (\%).} (a) On VersaPRM's text-only MMLU-Pro set, we weight 16 candidates by their minimum step score and average ten resamples (stage 2, seed A). (b) We use Qwen2.5-7B-Instruct \citep{yang2024qwen25} candidates for math and science and shared pools for code. We use the minimum step score for math and science and the last score for code. Stage-2 results average three seeds.}
\label{tab:downstream}
\end{table*}

\section{Expected Coverage and Repetition}
\label{app:coverage}
We quantify how much of each domain a fixed budget can cover (Table~\ref{tab:coverage}). Assume $B=27{,}000$ independent draws with replacement. Each draw selects domain $d$ with probability $p_d$ from Section~\ref{sec:method}, then samples uniformly from its $n_d$ trajectories. The no-replay run instead passes three times over its 8,900 science and code trajectories. Its row therefore reports exact counts.

Let $N_d$ count draws and $U_d$ count distinct trajectories sampled in domain $d$. Each trajectory has probability $(1-p_d/n_d)^B$ of never being drawn. Summing its inclusion probability over the domain gives
\begin{align}
\mathrm{E}[U_d] &= n_d\left[1-\left(1-\frac{p_d}{n_d}\right)^B\right],\\
C_d &= \mathrm{E}[U_d]/n_d,\\
\mathrm{E}[N_d-U_d] &= Bp_d-\mathrm{E}[U_d].
\end{align}
Here $C_d$ is expected coverage. Each occurrence after the first counts as a repeat. Switching from \textsc{BalPRM} to uniform sampling, repeats account for about 91\% of the extra code draws and 64\% of the extra science draws. These expectations describe exposure under the stated assumptions. They do not establish why F1 changes.

\begin{table*}[t]
\centering\footnotesize
\setlength{\tabcolsep}{1.6pt}
\begin{tabular*}{\textwidth}{@{\extracolsep{\fill}}lrrrrrrrrrrrr@{}}
\toprule
& \multicolumn{4}{c}{Math ($n=98{,}446$)} & \multicolumn{4}{c}{Science ($n=6{,}694$)} & \multicolumn{4}{c}{Code ($n=2{,}206$)}\\
\cmidrule(lr){2-5}\cmidrule(lr){6-9}\cmidrule(l){10-13}
Mixture & Draws & Distinct & Repeats & Cov. & Draws & Distinct & Repeats & Cov. & Draws & Distinct & Repeats & Cov.\\
\midrule
Proportional & 24761 & 21893 & 2868 & 22.2 & 1684 & 1489 & 195 & 22.2 & 555 & 491 & 64 & 22.2 \\
$\alpha=0.7$ & 22089 & 19786 & 2303 & 20.1 & 3364 & 2644 & 720 & 39.5 & 1547 & 1112 & 435 & 50.4 \\
\textsc{BalPRM} ($0.5$) & 19143 & 17397 & 1746 & 17.7 & 4992 & 3518 & 1473 & 52.6 & 2866 & 1604 & 1261 & 72.7 \\
$\alpha=0.3$ & 15285 & 14158 & 1128 & 14.4 & 6824 & 4279 & 2545 & 63.9 & 4891 & 1966 & 2925 & 89.1 \\
Uniform & 9000 & 8601 & 399 & 8.7 & 9000 & 4949 & 4051 & 73.9 & 9000 & 2169 & 6831 & 98.3 \\
No replay (3 epochs) & 0 & 0 & 0 & 0.0 & 20082 & 6694 & 13388 & 100.0 & 6618 & 2206 & 4412 & 100.0 \\
\bottomrule
\end{tabular*}
\caption{\textbf{Expected coverage and repeated draws at a budget of 27,000 trajectories.} Cov. is the percentage of the domain sampled at least once. Counts are independently rounded expectations under the sampling model in Appendix~\ref{app:coverage}, except for the no-replay row, which reports exact counts over three epochs. Positive weighting leaves the uniform sampling distribution unchanged.}
\label{tab:coverage}
\end{table*}

\end{document}